\pdfoutput=1
\documentclass{esannV2}
\usepackage{graphicx}
\usepackage[utf8]{inputenc}
\usepackage{amssymb,amsmath,array}
\usepackage{booktabs}
\usepackage[hidelinks]{hyperref}
\usepackage[acronym,nowarn]{glossaries}
\newacronym{cifa}{CIFA}{Certified Inverse Feature Attribution}
\newacronym{iavi}{IAVI}{Inverse Action-Value Iteration}
\newacronym{irl}{IRL}{Inverse Reinforcement Learning}
\newacronym{rl}{RL}{Reinforcement Learning}
\newacronym{gls}{GLS}{generalised least squares}
\newacronym{re}{RE}{relative error}
 
\newcommand{\E}{\mathbb E}

\newcommand{\ceilFitCount}{ten}             %
\newcommand{\ceilFitMin}{0.86}              %
\newcommand{\fitSignMin}{74}                %
\newcommand{\fitSignMax}{100}               %
\newcommand{\ceilFrozenLake}{0.70}          %
\newcommand{\ceilFourRooms}{0.81}           %
\newcommand{\relQueries}{225,600}           %
\newcommand{\relIssued}{41,272}             %
\newcommand{\likeMissignHi}{13}             %
\newcommand{\maxentMissignHi}{43}           %
\newcommand{\widthRedHi}{46}                %
\newcommand{\misspecEps}{5}                 %
\newcommand{\misspecCoverage}{99.6}         %
\newcommand{\misspecIssued}{5920}           %
\newcommand{\miceExclude}{25}               %
\newcommand{\miceReachR}{80}                %
\newcommand{\miceReachU}{20}                %
\newcommand{\miceJunctions}{63}             %
\newcommand{\miceJuncTowardBeforeR}{19}     %
\newcommand{\miceJuncTowardBeforeU}{25}     %
\newcommand{\miceWaterPairsIdent}{36}       %
\newcommand{\miceWaterPairsCertBeforeR}{12} %
\newcommand{\miceWaterPairsCertBeforeU}{3}  %
 
\begin{document}
\title{Certified Inverse Feature Attribution\thanks{Submitted to ESANN 2027, 35th European Symposium on Artificial Neural Networks, Computational Intelligence and Machine Learning, Bruges, Belgium, 21--23 April 2027.}}
\author{Yannick Vogt$^{1,3}$\thanks{Equal contribution.}, Kiana Farhadyar$^{1}$\footnotemark[2], Iman Nematollahi$^{1}$, Ilka Diester$^{1,3,4,5}$, \\ Gabriel Kalweit$^{2,1}$ and Maria Kalweit$^{1,2,3}$
      \thanks{This project was funded as part of BrainLinks-BrainTools, which is supported by the Federal Ministry of Economics, Science and Arts of Baden-W\"urttemberg within the sustainability programme for projects of the Excellence Initiative II. This work was also partly funded by CRIION gGmbH (Collaborative Research Institute Intelligent Oncology).
       }
      \vspace{.3cm}\\
      1- University of Freiburg - Freiburg - Germany
      \vspace{.1cm}\\
      2- Collaborative Research Institute Intelligent Oncology - Freiburg - Germany
      \vspace{.1cm}\\
      3- IMBIT//BrainLinks-BrainTools - Freiburg - Germany
      \vspace{.1cm}\\
      4- Bernstein Center Freiburg - Freiburg - Germany
      \vspace{.1cm}\\
      5- Optophysiology, Faculty of Biology - Freiburg - Germany
}
 \maketitle

\begin{abstract}
    \gls{irl} recovers a reward function from demonstrations, and feature attribution approaches identify the features driving expert behaviour. As reward functions that fit the same demonstrations can have contradictory attributions, explaining one of them explains a solver choice rather than the expert. We introduce \gls{cifa}, which explains all reward functions consistent with observed behaviour. Building
    on \gls{iavi}, it determines which attributions the data identify and certifies their signs with simultaneous confidence intervals. Guarantees hold under known dynamics and a stationary Boltzmann-rational expert
    with state-only reward. In 240 tabular environments, \gls{cifa} certified \relIssued{} of \relQueries{} attribution signs with none wrong, whereas a likelihood baseline without abstention gets up to
    \likeMissignHi\% of signs wrong. On real data from mice in a labyrinth, \gls{cifa} certifies a drive towards water before the first arrival at the water port.
\end{abstract}
\glsresetall

\section{Introduction}
\looseness=-1 \Gls{irl} recovers a reward function from
demonstrations \cite{ng2000irl,ziebart2008maxent}. Explaining which features drive the expert's behaviour is challenging for two reasons. First, rewards compatible with the same demonstrations \cite{cao2021identifiability} can disagree on the direction of a feature's effect, so explaining a single recovered reward makes conclusions dependent on solver choices. Second, finite demonstrations only estimate even an identified attribution,
and without a confidence interval a wrong sign is indistinguishable from a correct
one.

\looseness=-1 We introduce \gls{cifa}, which projects values compatible with
the inverse constraints of \gls{iavi} onto an additive model, identifies attributions via classical estimability \cite{searle1971linear}, and certifies a sign with beta-mixture confidence sequences \cite{howard2021sequences} only
when all compatible rewards agree. It rejects the expert model when no reward is
consistent. Identifiability results for \gls{irl} \cite{cao2021identifiability} characterise the compatible rewards, not
their attributions, and dynamic \gls{irl} \cite{ashwood2022dynamic} fits time-varying rewards by maximum a posteriori estimation, whereas \gls{cifa}
tests a stationary model and abstains on signs the data leave undetermined.\looseness=-1 

\section{Certified inverse feature attribution}\label{sec:method}

\subsection{Setting and inverse constraints}\label{sec:setting}
\looseness=-1 For states $s\in\mathcal S$ and actions $a\in\mathcal A$ of finite sets, let $P_{sa}\in[0,1]^{|\mathcal S|}$ be the known next-state distribution of pair $(s,a)$, let $\gamma\in(0,1)$ be the discount factor, and let a
stationary Boltzmann-rational expert with temperature $\tau>0$ select actions with
probability $\pi^E(a|s)\propto\exp(Q^*(s,a)/\tau)$, where $Q^*$ denotes
the optimal action values \cite{ng2000irl}. Demonstrations are trajectories of state--action pairs generated by this expert, and only their counts per pair enter \gls{cifa}. \gls{iavi} \cite{kalweit2020deep} inverts this
model in closed form by summing log-ratios over all action pairs. We instead fix one reference action $b$ per state, in practice the most frequently demonstrated one, and, assuming a state-only reward, compute the advantage of $a$ over $b$ as
\begin{equation*}
    \Delta Q^*(s;a,b)=        Q^*(s,a)-Q^*(s,b)=        \tau\log\frac{\pi^E(a|s)}{\pi^E(b|s)}
    =\gamma(P_{sa}-P_{sb})^\top V^*.
\end{equation*}

\looseness=-1 Stacking the rows $D_{sa}=\gamma(P_{sa}-P_{sb})^\top$ over all states $s$ and non-reference actions $a$ gives the
advantage operator $D\in\mathbb R^{|\mathcal S|(|\mathcal A|-1)\times|\mathcal S|}$,
so that $\Delta Q^*=DV^*$. This
characterises all compatible rewards, since every solution $V$ defines a
state-only reward $r_V(s)=V(s)-\gamma\max_aP_{sa}^\top V$ whose optimal action values induce the expert's Boltzmann policy.

\subsection{Attribution model}\label{sec:model}
\looseness=-1 We define finite-valued features $B_1,\ldots,B_d$ on a catalogue
$\mathcal S_{\mathrm{cat}}$ of reachable states, with reference distribution $\mu=\mathcal U(\mathcal S_{\mathrm{cat}})$.
\gls{cifa} explains values through an additive model with one term per
feature,
\begin{equation*}
    V_\theta(s)=\theta_0+\textstyle\sum_{i=1}^d g_i\!\left(B_i(s)\right),
    \qquad \E_{s\sim\mu}\big[g_i(B_i(s))\big]=0 ,
\end{equation*}
\looseness=-1 where $\theta=(\theta_0,g_1,\ldots,g_d)$, $\theta_0=\E_\mu[V_\theta]$, and $g_i$
assigns a credit to every value of $B_i$. With $\widehat{\Delta Q}$ the log-ratios of pseudo-count-smoothed action counts and $\hat\Sigma$ their delta-method covariance, we take the minimum-norm generalised least-squares solution
$\hat V$ of $\min_V\|\hat\Sigma^{-1/2}(DV-\widehat{\Delta Q})\|_2$ and set the closed-form estimate
$\hat g=H\hat V$. Here $H$ is the least-squares projection onto the additive model on
$\mathcal S_{\mathrm{cat}}$, centred under $\mu$, using
minimum norm to resolve features that coincide on $\mathcal S_{\mathrm{cat}}$, and $H_i$ extracts feature $i$.
As $D$ is rank-deficient, $\hat g$ depends on the chosen solution except on
identified attributions (Sec.~\ref{sec:ident}), whereas the certificates do not.

\looseness=-1 The value attribution
$\phi^{\mathrm{val}}_i(s)=g_i(B_i(s))$ measures feature $i$'s contribution
to the value of $s$. The decision attribution
$\phi^{\mathrm{dec}}_i(s;a,b)=D_{sa}V_i$, with
$V_i(s')=g_i(B_i(s'))$, measures its contribution to the advantage of $a$ over
$b$. Decision attributions sum to the advantage implied by $V_\theta$. Both are Shapley
values of the interventional game under the product of $\mu$'s marginals \cite{shapley1953value,janzing2020causal}. As $V_i=H_iV$, each is a weighted sum of state values,
$\phi=\ell^\top V$, with $\ell^\top=H_i[s,:]$ or $\ell^\top=D_{sa}H_i$.
Attributions, and hence certificates, are relative to the chosen features, $\mathcal S_{\mathrm{cat}}$, $\mu$ and the additive
model, and a certified sign is a property of this attribution, not a causal effect of the feature on behaviour.

\subsection{Identification and certification}\label{sec:ident}\label{sec:cert}
\looseness=-1 \noindent\textbf{Identification.} Suppose the expert advantages $D_{sa}V^*$ are known exactly for every visited pair $(s,a)$. Two value functions that both
reproduce them differ by some $h$ with
$D_{sa}h=0$ for every visited pair, so that every demonstrated advantage is unchanged. An attribution $\ell^\top V$
is therefore the same for all compatible rewards if and only if
$\ell^\top h=0$ for every such $h$, that is, if $\ell$ is a combination of the visited rows of $D$
\cite{searle1971linear}. Otherwise, some such $h$ has
$\ell^\top h\neq0$, and scaling $h$ makes the attribution arbitrarily
positive or negative. In practice, this is a rank test.

\looseness=-1 \noindent\textbf{Certification.} The catalogue $\mathcal S_{\mathrm{cat}}$ is fixed before sampling and closed under the dynamics. Let $n_{sa}$ be the number of times the expert took action $a$ in state $s$, and
$n_s=\sum_an_{sa}$ the number of visits to $s$. For a candidate value $p$ of $\pi^E(a|s)$, the
statistic $M_{sa}(p)$ compares the likelihood of the counts under a Beta$(\tfrac12,\tfrac12)$
mixture with their likelihood under $p$. At the true $p$ it is a martingale with mean one, since a stationary expert takes $a$ in $s$ with the same probability $\pi^E(a|s)$ at every visit, even when visits depend on the past, so by
Ville's inequality it ever exceeds $|\mathcal S_{\mathrm{cat}}|\,|\mathcal A|/\delta$ with
probability at most $\delta/(|\mathcal S_{\mathrm{cat}}|\,|\mathcal A|)$
\cite{howard2021sequences}. Each pair thus receives the anytime-valid confidence sequence
\begin{equation*}
    \Big\{p\in[0,1]:\ M_{sa}(p)=
    \frac{\mathrm{Beta}(n_{sa}+\tfrac12,n_s-n_{sa}+\tfrac12)}
    {\mathrm{Beta}(\tfrac12,\tfrac12)\,p^{n_{sa}}(1-p)^{n_s-n_{sa}}}
    <\frac{|\mathcal S_{\mathrm{cat}}|\,|\mathcal A|}{\delta}\Big\},
\end{equation*}
\looseness=-1 an interval $[\underline\pi_{sa},\overline\pi_{sa}]$ for $\pi^E(a|s)$.
Pairing the lower bound of one action with the upper bound of the reference bounds each advantage,
$l_{sa}\le \Delta Q^*(s;a,b)\le u_{sa}$, with
$l_{sa}=\tau\log(\underline\pi_{sa}/\overline\pi_{sb})$ and
$u_{sa}=\tau\log(\overline\pi_{sa}/\underline\pi_{sb})$. The attribution interval $I_\ell$ spans the minimum and maximum of $\ell^\top V$ over the feasible set $\mathcal V_\delta=\{V:l\le DV\le u\}$, two linear programs. If $\mathcal V_\delta\neq\emptyset$, every unidentified attribution has an infinite $I_\ell$, as can identified ones with zero counts.
By the union bound over all pairs, $l\le DV^*\le u$ holds with probability at least
$1-\delta$ simultaneously over all sample sizes and attributions, also for reference actions chosen from the data.
On this event, every $I_\ell$ covers its attribution of the target $HV^*$,
including its minimum-norm split of credit between coinciding features, and a sign is certified when $I_\ell$ excludes zero.
An empty $\mathcal V_\delta$ rejects the hypothesis that the demonstrations
come from a Boltzmann-rational expert with state-only reward under the known dynamics, at level $\delta$. An unknown $\tau$
rescales $l$, $u$ and every $I_\ell$ but leaves certified signs unchanged.\looseness=-1 

\section{Experiments}\label{sec:exp}

\begin{figure}[t]
    \centering\includegraphics[width=0.9\linewidth]{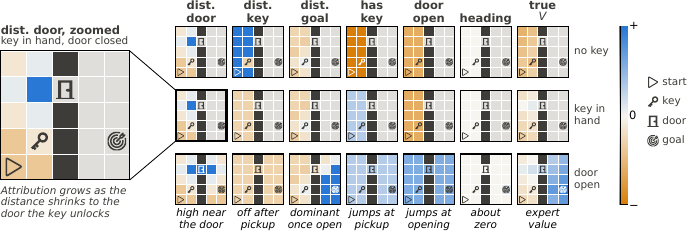}
    \caption{Value attributions of every feature (columns) for the true DoorKey
        reward per stage (rows), blue positive, unreachable cells grey and walls black.}
    \label{fig:doorkey}
\end{figure}
\begin{table}[t]\centering\footnotesize\setlength{\tabcolsep}{2.6pt}
\begin{tabular}{@{}lcccccccccc@{}}\toprule
 & \multicolumn{3}{c}{\acrshort{re}, small} & \multicolumn{3}{c}{\acrshort{re}, large} & \multicolumn{2}{c}{Cert., small (\%)} & \multicolumn{2}{c}{Cert., large (\%)}\\
\cmidrule(lr){2-4}\cmidrule(lr){5-7}\cmidrule(lr){8-9}\cmidrule(l){10-11}
Family & Lik. & MaxEnt & \acrshort{cifa} & Lik. & MaxEnt & \acrshort{cifa} & value & dec. & value & dec.\\\midrule
Objectworld & 0.06 & 0.47 & 0.07 & 0.01 & 0.46 & 0.01 & 5 & 0 & 40 & 29\\
DoorKey & 0.04 & 0.32 & 0.04 & 0.01 & 0.32 & 0.01 & 2 & 2 & 65 & 38\\
Empty & 0.05 & 0.10 & 0.05 & 0.01 & 0.09 & 0.01 & 3 & 1 & 42 & 43\\
FourRooms & 0.05 & 0.32 & 0.05 & 0.01 & 0.31 & 0.01 & 7 & 9 & 36 & 23\\
LavaGap & 0.54 & 0.76 & 0.54 & 0.32 & 0.76 & 0.32 & 0 & 0 & 2 & 0\\
Maintenance & 0.17 & 0.23 & 0.18 & 0.02 & 0.23 & 0.03 & 4 & 16 & 60 & 88\\
FrozenLake & 0.20 & 0.80 & 0.26 & 0.13 & 0.80 & 0.15 & 30 & 20 & 51 & 48\\
Additive & 0.04 & 0.10 & 0.04 & 0.01 & 0.09 & 0.01 & 30 & 33 & 78 & 71\\
Multiplicative & 0.03 & 0.24 & 0.04 & 0.01 & 0.23 & 0.01 & 24 & 5 & 71 & 51\\
Proxies & 0.04 & 0.12 & 0.05 & 0.01 & 0.10 & 0.01 & 13 & 0 & 39 & 25\\
Landmarks & 0.08 & 0.35 & 0.10 & 0.01 & 0.35 & 0.01 & 0 & 0 & 27 & 26\\
Factored & 0.06 & 0.13 & 0.08 & 0.01 & 0.12 & 0.01 & 11 & 1 & 77 & 75\\
\bottomrule\end{tabular}
\caption{Means over 20 instances. \acrshort{re} of value attributions for the likelihood baseline (Lik.), MaxEnt \acrshort{irl} after its best rescaling (its reward is fixed up to scale) and \acrshort{cifa}, and certified shares (Cert.) of \acrshort{cifa}, for the small and large sample, certified shares over non-trivial attributions, not zero by construction.}\label{tab:sa}\end{table}
 
\looseness=-1 We evaluate 20 instances of each of twelve tabular families (240
environments, Table~\ref{tab:sa}), Objectworld \cite{levine2011gpirl}, four MiniGrid-style
tasks such as DoorKey (Fig.~\ref{fig:doorkey}), Maintenance, FrozenLake $8\times8$ and five controlled families, synthetic tasks with known feature structure. Distances use quantile bins and categorical
features remain exact. Each instance's $\tau$ makes the median $|\log(\pi^E(a|s)/\pi^E(b|s))|$
over action pairs with different successors equal to 1, so experts are comparably stochastic across value scales.
Demonstrations comprise a small ($N=4096$) or large ($N=65536$) sample of $N$ trajectories of length 20 with $s_0\sim\mathcal U(\mathcal S_{\mathrm{cat}})$, and every queried attribution is identified. We average over three demonstration seeds and twenty random
query states per instance at $\delta=0.05$.

\looseness=-1 We compare against a likelihood baseline, which maximises the likelihood of the demonstrated actions under the known dynamics with \gls{cifa}'s smoothing and additive model, a
per-advantage baseline that bounds each advantage by \gls{cifa}'s bounds $[l_{sa},u_{sa}]$
without the inverse constraints, and maximum-entropy (MaxEnt) \gls{irl} \cite{ziebart2008maxent} explained with the same additive model, all on the same demonstrations and query states. The true attribution is that of the true values under the same additive model. We measure the \gls{re}
$\|\hat\phi-\phi\|/\|\phi\|$ of value attributions and evaluate signs also for decision attributions
of a fixed action pair.

\begin{figure}[t]
    \centering\includegraphics[width=\linewidth]{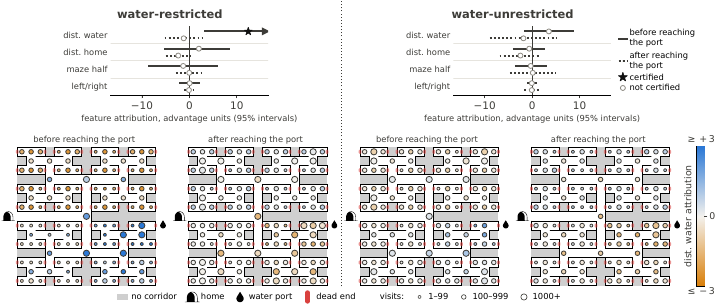}
    \caption{Mice, bouts split at the first arrival at the port. Top, contrasts of each feature (port minus farthest nodes, dead ends minus second junction level, port half minus other half, right minus left child), with 95\% intervals. Bottom, the
        water-distance attribution of every node (colour, blue positive, fitted values, $\mu$ on the
        nodes visited in that phase) and its visits (size).}
    \label{fig:mice}
\end{figure}

\looseness=-1 Fitted to the true values, the additive model reaches
$R^2\ge\ceilFitMin$ in \ceilFitCount{} of twelve families and reproduces \fitSignMin--\fitSignMax\% of decision signs, except FourRooms ($R^2=\ceilFourRooms$) and FrozenLake ($\ceilFrozenLake$), which miss feature interactions or state information. \Gls{cifa}'s closed-form estimate stays competitive with the likelihood baseline, and more demonstrations decrease the \gls{re} of both estimates in every family and raise \gls{cifa}'s certified shares (Table~\ref{tab:sa}), though slowly in LavaGap and FrozenLake, whose experts rarely
take some actions. The \gls{re} of MaxEnt, which assumes a different expert, is higher and changes little with $N$. None of the \relIssued{} certified signs was wrong, and all \relQueries{}
attribution intervals contained the true attribution. Without abstention, the likelihood baseline assigns the wrong sign to up to \likeMissignHi\% of attributions with the
small sample, and MaxEnt to up to \maxentMissignHi\%. Coupling the advantages through $V$ narrows
their intervals by up to \widthRedHi\% relative to the per-advantage baseline. With
\misspecEps\% uniform noise over existing successors in the dynamics, \misspecCoverage\% of intervals still contained the true attribution and none of \misspecIssued{} certified signs
was wrong.

\looseness=-1 We also apply \gls{cifa} to a water-restricted and an unrestricted cohort of ten mice exploring a labyrinth with a
water port \cite{rosenberg2021mice}, a binary tree of 63 junctions and 64 dead ends whose entrance leads home. A bout is an excursion from home into the labyrinth. We use four
features, the distances to the water port and to home, the maze half, and left
versus right child, all bouts except the first \miceExclude{} per
animal, and $\tau=1$. A state is a node, and the
actions are its neighbours. As the reward may change once the mouse has reached the port, we add this to the state, split every bout at its first arrival there, and report certificates per phase at $\delta=0.05$ (Fig.~\ref{fig:mice}). Coverage assumes one stationary policy per cohort and phase, pooled over mice. We compare the levels of a feature through contrasts, differences between its value attributions at two levels. Every move changes the depth in the tree by one, so only contrasts between levels of equal depth parity are identified. Water-restricted mice reach the port in \miceReachR\% of bouts. Before the first arrival, the advantage of the port direction is certified positive at \miceJuncTowardBeforeR{} of \miceJunctions{} junctions and negative at none, and water distance is the only feature with certified contrasts, \miceWaterPairsCertBeforeR{} of its \miceWaterPairsIdent{} identified ones, all towards the port. After it, no water-distance contrast is certified, and the junctions along the port corridor certify the way back, as after any dead end. Unrestricted mice reach the port in \miceReachU\% of bouts, so their first phase is mostly exploration. Turn biases still certify the port direction at \miceJuncTowardBeforeU{} junctions, but only \miceWaterPairsCertBeforeU{} water-distance contrasts are certified before the first arrival and none after. A placebo port at any other dead end certifies none of them, so the port is not merely a dead end where a bout turns back.

\section{Conclusion}\label{sec:conclusion}
\looseness=-1 Certified signs were never wrong in 240 environments, also under perturbed dynamics. For mice,
\gls{cifa} certified a drive towards water that a placebo port does not show. Extensions include learned
dynamics, non-stationary experts and deep inverse Q-learning \cite{kalweit2020deep}.

\begin{footnotesize}
    \bibliographystyle{unsrt}
    \bibliography{refs}
\end{footnotesize}
\end{document}